\documentclass[10pt,twocolumn,letterpaper]{article}

\usepackage[pagenumbers]{cvpr} 

\usepackage{tabularx}
\usepackage{amsmath,amssymb}
\usepackage{xspace}
\usepackage[dvipsnames]{xcolor}
\usepackage{booktabs}
\usepackage{multirow}
\usepackage{colortbl}
\usepackage{comment}

\providecommand{\mypara}[1]{%
\smallskip
\noindent\textbf{#1.}%
}

\newcommand{\name}{ActionMeshV2\xspace}
\newcommand{\namemesh}{ActionMeshV2$_\text{mesh}$\xspace}
\newcommand{\namegs}{ActionMeshV2$_\text{GS}$\xspace}
\newcommand{\projectwebpage}{\textbf{\href{https://actionmeshv2.rsabathier.com}{https://actionmeshv2.rsabathier.com}}}
\newcommand{\actionmesh}{ActionMesh\xspace}
\newcommand{\triposg}{TripoSG\xspace}
\newcommand{\triposplat}{TripoSplat\xspace}
\newcommand{\actionbench}{ActionBench\xspace}
\newcommand{\actionbenchlong}{ActionBench-Long\xspace}
\newcommand{\decouplername}{decoupler\xspace}
\newcommand{\couplername}{coupler\xspace}
\newcommand{\Decouplername}{Decoupler\xspace}

\newcommand{\vidtofour}{video-to-4D\xspace}
\newcommand{\Vidtofour}{Video-to-4D\xspace}
\newcommand{\vidthreedtofour}{\{3D+video\}-to-4D\xspace}

\newcommand{\nframes}{T}                
\newcommand{\nanchors}{K}               
\newcommand{\nlatents}{L}               
\newcommand{\npts}{N}                   
\newcommand{\latentdim}{C}              
\newcommand{\iddim}{C_{\textrm{id}}}    
\newcommand{\nskin}{S}                  
\newcommand{\fstep}{\tau}               
\newcommand{\repmesh}{\textrm{mesh}}
\newcommand{\repgs}{\textrm{GS}}

\newcommand{\shape}{\mathcal{X}}
\newcommand{\shaperef}{\mathcal{X}^{*}}
\newcommand{\meshref}{\mathcal{M}^{*}}
\newcommand{\verts}{\mathbf{V}}
\newcommand{\faces}{\mathbf{F}}
\newcommand{\vtx}{\mathbf{v}}
\newcommand{\frames}{\mathbf{I}}                  
\newcommand{\pts}{\mathbf{X}}                     
\newcommand{\ptsref}{\mathbf{X}^{*}}
\newcommand{\supp}{\mathcal{Q}}                   
\newcommand{\warp}{\Phi}                          
\newcommand{\rigid}{g}                            

\newcommand{\latent}{\mathbf{Z}}
\newcommand{\latentpred}{\widehat{\mathbf{Z}}}
\newcommand{\latentref}{\mathbf{Z}^{*}}
\newcommand{\idlatent}{\mathbf{Id}^{*}}
\newcommand{\idpose}{\mathbf{Id}}
\newcommand{\latentspace}{\mathbb{R}^{\nlatents\times\latentdim}}

\newcommand{\anchors}{\mathbf{A}}
\newcommand{\anchor}{\mathbf{a}}
\newcommand{\apos}{\mathbf{p}}
\newcommand{\arot}{\mathbf{r}}
\newcommand{\anchorref}{\mathbf{A}^{*}}
\newcommand{\traj}{\mathbf{A}_{1:\nframes}}
\newcommand{\trajpred}{\widehat{\mathbf{A}}_{1:\nframes}}
\newcommand{\trajnoisy}{\mathbf{A}_{1:\nframes}^{(\fstep)}}
\newcommand{\anchordim}{9}
\newcommand{\anchorspace}{\mathbb{R}^{\nanchors\times\anchordim}}

\newcommand{\enc}{\mathcal{E}}                         
\newcommand{\fps}{\operatorname{FPS}}                  
\newcommand{\dcp}[1][]{\mathcal{D}\ifx\relax#1\relax\else_{#1}\fi} 
\newcommand{\cpl}[1][]{\mathcal{C}\ifx\relax#1\relax\else_{#1}\fi} 
\newcommand{\denoiser}{\mathcal{G}}
\newcommand{\denoiseram}{\mathcal{G}_{\textrm{AM}}}    
\newcommand{\vidfeat}{\mathbf{c}}                      

\newcommand{\geod}{d_{\textrm{geo}}}           
\newcommand{\nbr}{\mathcal{N}}                 
\newcommand{\skinw}{w}                         
\newcommand{\rot}{\mathbf{R}}
\newcommand{\trans}{\mathbf{t}}
\newcommand{\bandwidth}{\sigma}

\newcommand{\anchorsep}{\mathbf{A}^{\dagger}}
\newcommand{\latentsep}{\mathbf{Z}^{\dagger}}
\newcommand{\meshsep}{\mathcal{M}^{\dagger}}

\newcommand{\losscross}{\mathcal{L}_{\textrm{cross}}}

\newcommand{\cdthreem}{\textrm{CD\text{-}3D}}
\newcommand{\cdfourm}{\textrm{CD\text{-}4D}}
\newcommand{\cdmm}{\textrm{CD\text{-}M}}
\newcommand{\lpipsm}{\textrm{LPIPS}}
\newcommand{\psnrm}{\textrm{PSNR}}
\newcommand{\ssimm}{\textrm{SSIM}}
\newcommand{\cdthree}{$\cdthreem$\xspace}
\newcommand{\cdfour}{$\cdfourm$\xspace}
\newcommand{\cdm}{$\cdmm$\xspace}
\newcommand{\lpips}{$\lpipsm$\xspace}
\newcommand{\psnr}{$\psnrm$\xspace}
\newcommand{\ssim}{$\ssimm$\xspace}

\newlength{\gainwidth}
\newcommand{\speedupsub}[1]{\textsubscript{\,\textbf{{\boldmath$\times$}#1}}}
\newcommand{\speedup}[2]{\hphantom{\speedupsub{#2}}#1\speedupsub{#2}}
\definecolor{oursrow}{gray}{0.93}

\definecolor{srcTripo}{HTML}{EFE7FB}   
\definecolor{srcHyA}{HTML}{FDE8D7}     
\definecolor{srcHyB}{HTML}{FBE3EA}     
\newcommand{\nosrc}{{\setbox0\hbox{H3D-2.0}\makebox[\wd0]{--}}}

\newif\ifshowcomments
\showcommentstrue
\ifshowcomments

\else
\makeatletter
\newcommand{\hiddennote}[1]{\@bsphack\@esphack}
\makeatother

\fi

\usepackage{microtype}
\usepackage{xspace}
\usepackage{soul}

\definecolor{cvprblue}{rgb}{0.21,0.49,0.74}
\usepackage[pagebackref,breaklinks,colorlinks,allcolors=cvprblue]{hyperref}

\def\confName{CVPR}
\def\confYear{2027}

\title{\name: Self-Supervised 3D Shape Factorization for Long 4D Generation}

\author{
Remy Sabathier$^{1,3}$ \hspace{2em} David Novotny$^2$ \hspace{2em} Niloy J. Mitra$^3$ \hspace{2em} Tom Monnier$^1$\\
$^1$Meta \hspace{2em} $^2$SpAItial \hspace{2em} $^3$University College London
}

\begin{document}

\twocolumn[{%
\renewcommand\twocolumn[1][]{#1}%
\maketitle
\vspace*{-.4in}
\begin{center}
  \projectwebpage
\end{center}
\begin{center}
  \includegraphics[width=1.0\linewidth]{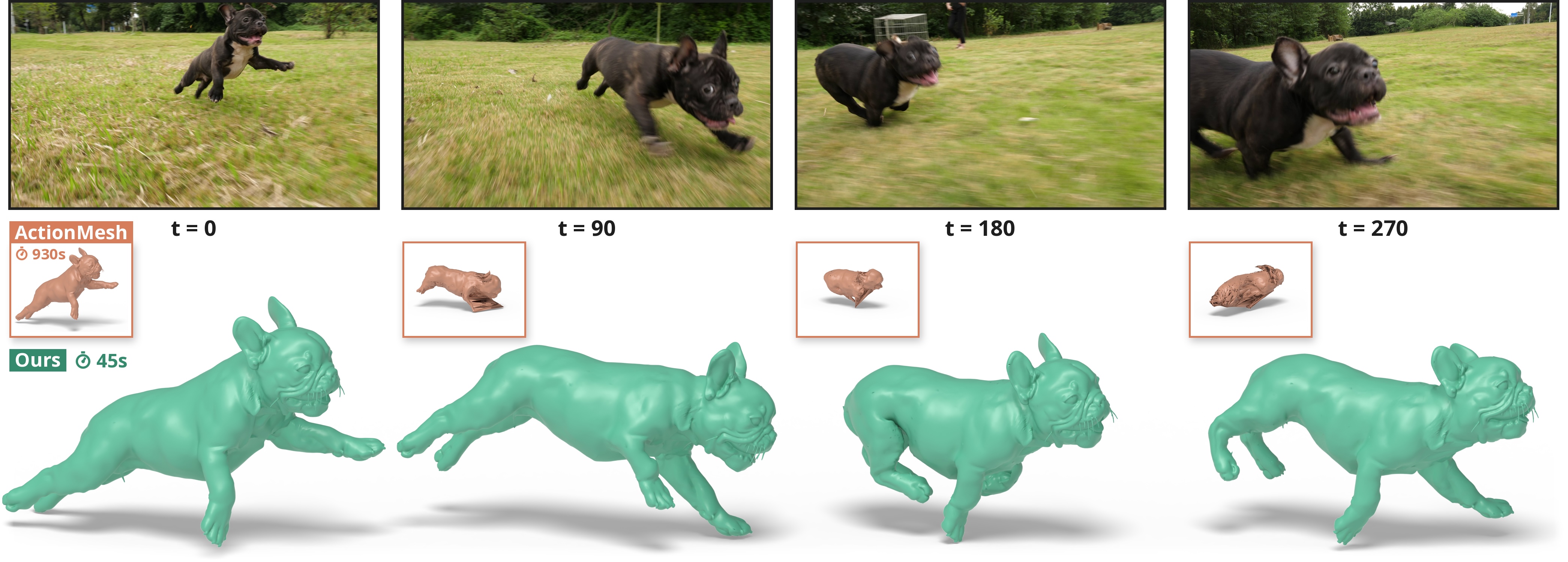}
  \captionof{figure}{
    \textbf{Self-Supervised 3D Shape Factorization for Long 4D Generation.}
    Given a long video as input (270 frames), prior 4D generation works like \actionmesh~\citep{actionmesh2026} typically fail because of temporal drift.
    Our method, \name, instead preserves the 3D shape quality all the way, while predicting accurate motions even in challenging cases (blur, strong occlusion) and being faster ($20\times$ on this video).
  }
  \label{fig:splash}
\end{center}
\vspace{0.5em}
}]

\begin{abstract}

Animating a 3D asset should change how it moves, not what it is.
Yet recent feed-forward video-to-4D methods either regenerate the 3D latent of the asset at every frame, which is costly and lets its shape degrade, or only generate motion specific to mesh vertices or 3D Gaussians.
We introduce \name, which animates a given 3D asset to follow the motion of a video, by building on generic VecSet latents of pretrained 3D generators.
Our key insight is to factorize this 3D latent into a fixed \emph{identity}, describing the shape of the asset, and a compact \emph{pose}, given by a sparse set of explicit deformation nodes on its surface.
Specifically, a learned \decouplername extracts an identity from the latent, and, its counterpart, the \couplername combines it with the nodes of any new pose to recover the latent of the animated asset.
Animation thus reduces to generating pose sequences, with a motion diffusion model conditioned on the video and on the identity extracted once from the reference.
This motion space is compact, with only 128 nodes per frame instead of thousands of latent tokens, and representation-agnostic, so that a single motion diffusion model animates both meshes and 3D Gaussians.
Moreover, since the identity is never generated, it cannot drift, even on long sequences.
On \actionbench, \name outperforms prior work for both representations while being 11$\times$ faster than \actionmesh end to end, and improves over it by up to 23\% on long sequences.

\end{abstract}
\section{Introduction}
\label{sec:intro}

Generating an animated 3D asset from a video is a central problem in 3D content creation, from video games to virtual reality.
Recent feed-forward video-to-4D models~\citep{yenphraphai2025shapegen4d,actionmesh2026,li2025ss4d,helix4d2026,kwon2026morphos} typically extend pretrained 3D generators with cross-frame attention to jointly generate one 3D latent for every frame.
As a result, the generation process is slow and as costly as generating the same shape multiple times.
Worse, the shape of the asset is regenerated together with its pose and can drift over time, especially on long sequences, as for \actionmesh~\citep{actionmesh2026} in \cref{fig:splash}.

Our key observation is that shape and motion have \emph{asymmetric} representational demands:
fine geometric details require a high-capacity representation but stay the same over time, while the motion can be described compactly once the shape is known.
We thus hypothesize that an animated 3D shape can be factorized into a single \emph{identity}, shared by all frames, and a compact \emph{pose} per frame, on which all the temporal computation concentrates.
The challenge is to learn this factorization without any supervision on the identity, and from the latent representations of pretrained 3D generators~\citep{li2025triposg,2026triposplat} which entangle identity and pose.

In this paper, we introduce \textbf{\name}, a state-of-the-art video-to-4D generation model that remains temporally consistent even over long videos.
Compared to prior works generating a sequence of 3D shapes, our key insight is to model 4D as a single identity code coupled with a sequence of generated low-dimensional poses.
This decomposition relies on a self-supervised model that factorizes a 3D shape into an implicit identity and an explicit, predefined pose.
Specifically, we represent a pose by a small set of \emph{deformation nodes}, where each node is defined as a 3D point on the surface associated with a rotation.
Intuitively, this representation relies on the key assumption that most real motion is locally rigid, so any pose of a mesh can be obtained by blending the rigid transforms of the nodes over nearby vertices.
This parametrization is reminiscent of classical deformation models in computer graphics, such as Linear Blend Skinning~\citep{magnenat1988lbs} and Embedded Deformation~\citep{sumner2007embedded}.
The factorization is learned by a pair of modules: a \emph{\decouplername}, which extracts an identity code from the latent of a posed asset and nodes sampled on its surface, and a \emph{\couplername}, which recovers the latent from this identity code and the nodes associated to a different pose.
They are trained jointly in a self-supervised way using a cross-consistency loss.

Equipped with such a factorization model, animation reduces to generating a sequence of poses.
We train a motion diffusion model for this, conditioned on the video input and on an identity code extracted once from the associated object.
By construction, the identity cannot drift, since it is never generated: only the nodes are.
This matters most on long videos, which are generated window by window: whereas methods that regenerate the shape at every frame accumulate its errors from one window to the next, \name keeps the same identity code for all windows, so that the last frame preserves the details of the first.
Our design is also efficient: with 128 nodes per frame, the self-attention blocks run over far fewer tokens than prior 4D generators (\eg, \actionmesh~\citep{actionmesh2026} uses 2048 tokens per latent), which in turn makes \name significantly faster (\eg, $11\times$ compared to \actionmesh).
Finally, nodes being representation-agnostic, enables training a single diffusion model to animate both meshes and 3D Gaussians.

We evaluate \name on \actionbench~\citep{actionmesh2026} and on \actionbenchlong, a new benchmark of 91-frame sequences, against video-to-4D methods for meshes~\citep{chen2026motion3to4,jiang26mesh4d,actionmesh2026} and 3D Gaussians~\citep{ren2024l4gm,zhang2025gaussian,li2025ss4d}.
\name outperforms prior work for both representations, and improves over \actionmesh by up to 23\% on long sequences.

\mypara{Summary}
We make three contributions:
\begin{itemize}
    \item A self-supervised model which factorizes 3D latents into an identity and an explicit pose defined by a small set of deformation nodes.
    \item An efficient and versatile video-to-4D model generating 4D as a single shape identity coupled with a sequence of compact poses. 
    \item State-of-the-art 4D performances for both meshes and 3D Gaussians, with no identity drift on long sequences.
\end{itemize}

\section{Related Work}
\label{sec:related_work}

\begin{figure*}[t]
  \centering
  \includegraphics[width=\textwidth]{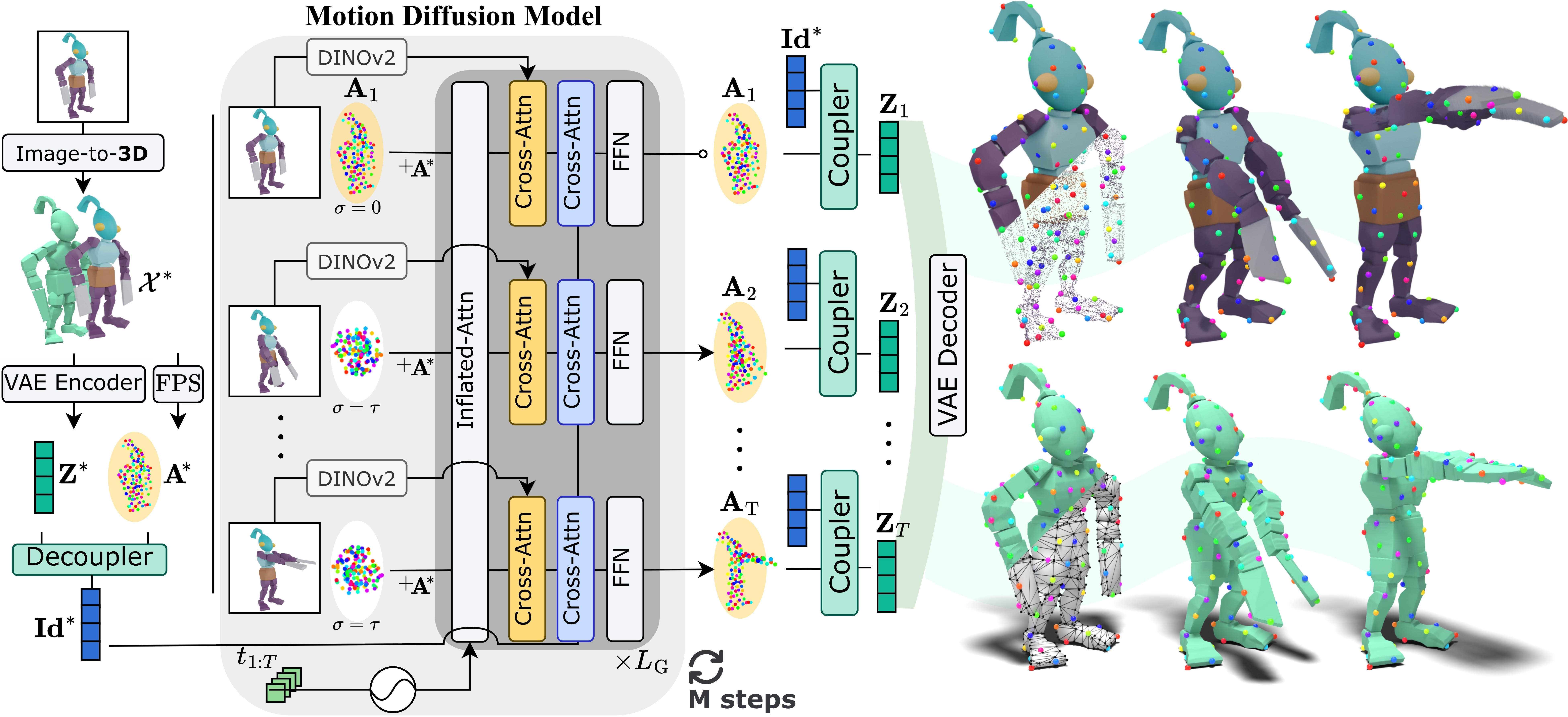}
  \caption{\textbf{Overview.}
    (\textit{Left}) Given a video, we use an image-to-3D model applied on the first frame to compute a reference 3D asset (mesh or 3D Gaussians), from which its associated VecSet latent $\latentref$ is decoupled from the surface deformation nodes $\anchorref$ to produce the identity $\idlatent$.
    (\textit{Middle}) Our motion diffusion model generates the sequence of remaining deformation nodes, conditioned on the video and the asset identity $\idlatent$. 
    (\textit{Right}) The coupler recombines $\idlatent$ and generated deformation node into a latent which is decoded into the 3D asset of that frame. Note that for meshes, deformation nodes are directly applied to the reference mesh, hence preserving its topology.
  }
  \label{fig:architecture}
\end{figure*}


\mypara{3D latents and identity--pose factorization}
Recent 3D generators encode an asset either as a VecSet, an unordered set of latent tokens~\citep{zhang2023vecset} used for meshes~\citep{li2025triposg,hunyuan3d21} and 3D Gaussians~\citep{2026triposplat}, or as a structured latent on sparse voxels~\citep{xiang2024structured,xiang2025nativecompactstructuredlatents}.
Such a latent entangles the identity of the asset with its pose.
For one category of deformable shapes, such as humans or animals, dedicated models disentangle the two with cross-consistency losses~\citep{zhou2020unsupervised,song2023xdualnet} or separate shape and deformation latents~\citep{palafox2021npms,zhang2025dnf,uddin2025dilod,Wei2024M2V,AnimalAvatars2024}.
Make-It-Poseable~\citep{guo2025makeitposeable} re-poses 3D characters directly in the frozen VecSet latent of Hunyuan3D~2.1~\citep{hunyuan3d21}, conditioned on a dense encoding of their skeleton.
To relate latents across poses, several works encode them from support points carried by the deformation, so that their tokens correspond~\citep{yenphraphai2025shapegen4d,2026sculpt4d,jiang26mesh4d,Wei2024M2V,guo2025makeitposeable}.
In contrast to these models, each tied to one category or one representation, we factor the frozen VecSet latents of category-agnostic generators~\citep{li2025triposg,2026triposplat} into a pose-invariant identity and an explicit pose given by deformation nodes, with a cross-consistency loss~\citep{zhou2020unsupervised} applied token by token.

\mypara{Motion representations}
Animating an asset requires a motion representation: a set of primitives whose motion propagates to the surface.
Classical approaches blend the transformations of skeleton bones~\citep{magnenat1988lbs} or deformation-graph nodes~\citep{sumner2007embedded,newcombe2015dynamicfusion} over the surface, and learned motion transfer predicts per-face Jacobians~\citep{muralikrishnan2024trj,muralikrishnan2025smf}.
Learned rigging predicts a skeleton and skinning weights from a static mesh~\citep{xu2020rignet,zhang2025unirig,song2025magicarticulate}.
RigMo~\citep{zhang2026rigmo} learns surface Gaussian bones with skinning weights and diffuses latents of their per-frame rigid motions.
Dynamic reconstruction and optimization-based video-to-4D methods fit sparse rigid controls to each video, which drive 3D Gaussians~\citep{huang2024scgs,wu2024sc4d,lei2025mosca,wang2024shapeofmotion} or mesh vertices through geodesic neighborhoods~\citep{li2024dreammesh4d}.
Landmarks tracked in the attention maps of a frozen 4D generator can also be propagated to the mesh via geodesic rigid skinning~\citep{2026fast4d}.
In contrast, our deformation nodes, surface points with a position and a rotation, are generated rather than optimized or tracked per video, and deform meshes through geodesic weights computed on the reference instead of learned skinning weights.

\mypara{Video-to-4D generation}
Optimization-based methods fit a dynamic representation to each video using image, multi-view or 3D generative priors~\citep{jiang_consistent4d_2023,dg4d2024,zeng2024stag4d,wu2024sc4d,li2024dreammesh4d,Xie2024SV4DD3,Yao2025SV4D2E,Wu2024CAT4DCA,chen2025v2m4}, which takes minutes to hours per object.
Among feed-forward methods, a first family generates the full asset at every frame: they regress 3D~\citep{ren2024l4gm} or 4D~\citep{xu20254dgt} Gaussians, interpolate triplanes between keyframes~\citep{sabathier2025lim}, extend pretrained VecSet~\citep{yenphraphai2025shapegen4d,actionmesh2026,2026sculpt4d} or structured-latent~\citep{li2025ss4d,helix4d2026,kwon2026morphos} generators with attention across frames, or generate a joint 4D latent~\citep{2026velox}.
Most of them decode a separate shape at each frame, without correspondences across frames.
Even with sparse attention~\citep{2026sculpt4d,helix4d2026}, temporal compression~\citep{li2025ss4d} or key-value caching~\citep{kwon2026morphos}, they generate the identity together with the motion, which is wasteful since it stays fixed over time, and lets its errors accumulate.
A second family only generates the motion of a fixed shape.
For meshes, they diffuse latents of dense deformation fields~\citep{jiang26mesh4d,shi2025driveanymesh}, regress point trajectories~\citep{chen2026motion3to4} or generate vertex trajectories from text~\citep{aamesh2025,aameshplusplus2026}; for 3D Gaussians, they diffuse variation fields of canonical Gaussians~\citep{zhang2025gaussian}.
BLARM~\citep{2026blarm} regresses the rigid transformations of a few latent components from the video and blends them over the given mesh with learned skinning weights.
\actionmesh~\citep{actionmesh2026} bridges both families, by converting its per-frame shapes into deformations of the reference mesh.
However, all these methods model motion in the space of one representation, mesh vertices or Gaussians.
Like this second family, we only generate the motion of a fixed shape, with $\nanchors{=}128$ tokens per frame instead of thousands~\citep{yenphraphai2025shapegen4d,actionmesh2026,2026sculpt4d,li2025ss4d,helix4d2026,kwon2026morphos}.
Unlike it, our deformation nodes belong to no representation, so that a single motion diffusion model animates the VecSet latents of both \triposg~\citep{li2025triposg} (meshes) and \triposplat~\citep{2026triposplat} (3D Gaussians).

\section{Method}
\label{sec:method}

Given a monocular video depicting an object in motion and a reference 3D asset $\shaperef$ of that object (either a mesh or 3D Gaussians), our goal is to animate the reference asset so that it follows the motion of the video.
The reference asset is either provided by the user or obtained with an off-the-shelf image-to-3D model.

Our key idea is to keep the \emph{identity} of the asset fixed, from its coarse structure to its fine geometric details, and to only generate its \emph{pose} at every frame.
We first review VecSet latents~\citep{zhang2023vecset} and temporal 3D diffusion~\cite{actionmesh2026}, which we build upon (\cref{sec:prelim}).
We then introduce our 3D shape factorization process into identity and pose (\cref{sec:decoupling}), as well as our pose sequence generation stage, conditioned on the video and on the identity (\cref{sec:denoiser}).
Finally, we describe how to animate a 3D asset given the generated pose sequence (\cref{sec:graph}).
\Cref{fig:architecture} shows our method overview.

\subsection{Preliminaries}
\label{sec:prelim}

\mypara{VecSet latents}
Following~\citep{zhang2023vecset}, a VecSet VAE encodes a 3D asset $\shape$ from $\npts$ points $\pts \in \mathbb{R}^{\npts\times 3}$ sampled on its surface, with per-point features that we omit for clarity.
Each of its $\nlatents$ latent tokens is initialized from one \emph{support point}, selected by farthest-point sampling (FPS) with indices $\supp = \fps_{\nlatents}(\pts)$, and gathers information from all $\npts$ points by a cross-attention block followed by several self-attention blocks.
The resulting VAE encoder $\enc$ produces a latent $\latent$ such that
$
    \latent = \enc(\pts, \supp) \in \latentspace,
    \label{eq:vecset}
$
and the VAE decoder maps the latent back to the asset (e.g. a signed distance field, from which a mesh is extracted).
Token $\ell$ thus describes the asset around its support point, and its index carries no other meaning: the points and the support points change every time the asset is sampled.

\mypara{Temporal 3D diffusion}
\actionmesh~\citep{actionmesh2026} extends a pretrained 3D diffusion transformer to jointly generate a sequence of $\nframes$ latents $\latent_{1:\nframes} \in \mathbb{R}^{\nframes\times\nlatents\times\latentdim}$ from the video frames $\frames_{1:\nframes}$.
Given the reference latent $\latentref$ associated to $\shaperef$ and per-frame video features $\vidfeat_{1:\nframes}$, the generator $\denoiseram$ predicts them from their noisy versions $\latent_{1:\nframes}^{(\fstep)}$ at flow step $\fstep$:
$
    \latentpred_{1:\nframes} = \denoiseram\big(\latent_{1:\nframes}^{(\fstep)}, \fstep \,\big|\, \latentref, \vidfeat_{1:\nframes}\big).
    \label{eq:actionmesh}
$
The reference latent only serves as noise-free context, so the identity of every other frame is still generated, $\nframes$ times.
Moreover, its self-attention is inflated over all $\nframes\nlatents$ tokens of the sequence, at a cost of $\mathcal{O}\big((\nframes\nlatents)^2\big)$.

\subsection{Factorizing 3D Shape into Identity and Pose}
\label{sec:decoupling}

\begin{figure}[t]
  \centering
  \includegraphics[width=\linewidth]{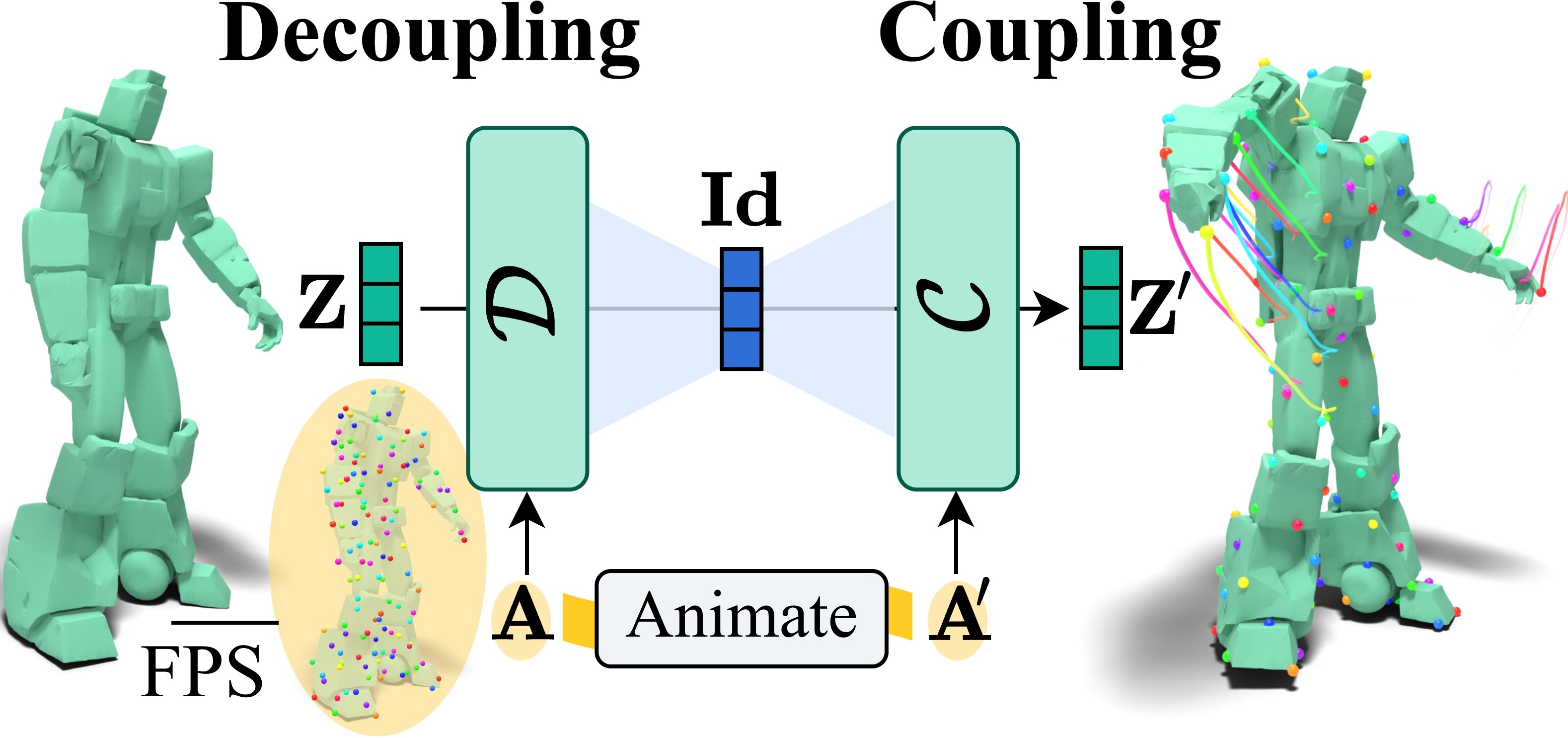}
  \caption{\textbf{\Decouplername and \couplername.}
  (\textit{Left}) The \decouplername factorizes the VecSet latent $\latent$ of an asset into an identity $\idpose$, given its surface deformation nodes $\anchors$ modeling its pose.
  (\textit{Right}) The \couplername inverts it: from the identity $\idpose$ and the nodes $\anchors'$ moved to a new pose (curves), it reconstructs the latent $\latent'$ of the asset in that pose.}
  \label{fig:coupler}
\end{figure}

We seek a factorization of 3D shapes (represented by their VecSet latents) into a pose-invariant identity and a pose in the form of deformation nodes.
To do so, we learn a pair of decoupler and coupler using a self-supervised cross-pose consistency training, which relies on the assumption that two posed shapes sampled from an animation should share the same identity.
We next describe the details and~\Cref{fig:coupler} illustrates the process.

\mypara{Deformation nodes}
Following traditional deformation models~\cite{magnenat1988lbs,sumner2007embedded}, we represent the pose of an asset with a small set of $\nanchors$ deformation nodes $\anchors$, each associated to a position and a rotation:
\begin{equation}
    \anchors = \left\{ \anchor_k = \begin{bmatrix} \apos_k \\ \arot_k \end{bmatrix} \right\}_{k=1}^{\nanchors} \in \anchorspace,
    \label{eq:nodes}
\end{equation}
where $\apos_k\in\mathbb{R}^3$ is the node position and $\arot_k\in\mathbb{R}^6$ the 6D representation~\citep{rotation6d2019} of its rotation $\rot_k\in SO(3)$, which is continuous and thus well suited to regression. 
We denote by $\anchors_t$ the nodes at frame $t$, with rotations relative to the reference pose. 
In practice, $\nanchors{=}128$, and given an asset, we associate deformation nodes by sampling $\nanchors$ points on its surface (its Gaussian centers for 3D Gaussians) using FPS.

\mypara{\Decouplername and \couplername}
The \decouplername's goal is to remove from a latent $\latent$ the pose information carried by its nodes $\anchors$ and produce a pose-invariant identity code $\idpose$, such that:
\begin{equation}
    \idpose = \dcp(\latent, \anchors) \in \mathbb{R}^{\nlatents\times\iddim}.
\end{equation}
On the other hand, the \couplername aims at performing the inverse: given an identity code and a new pose $\anchors'$, its goal is to combine them to predict the latent $\latent'$ associated to the asset in that specific pose:
\begin{equation}
    \latent' = \cpl(\idpose, \anchors') \in \latentspace.
\end{equation}

\mypara{Cross-pose consistency training}
We learn the \decouplername/\couplername jointly in a self-supervised fashion by making sure that the identity is consistent across different poses.
Specifically, given an animated asset, we first sample two posed shapes $i$ and $j$, each augmented with a random rigid transformation, and encoded into latents by $\enc$.
Note that, it is important that the inputs are encoded in a synchronized way, which is described later.
Then, identity $\idpose_i$ of pose $i$ is computed by averaging the \decouplername output over $P$ copies augmented with random rigid transformations $\rigid_p$, such that:
\begin{equation}
    \idpose_i = \frac{1}{P} \sum_{p=1}^{P} \dcp\big(\enc(\rigid_p \cdot \pts_i,\, \supp),\, \rigid_p \cdot \anchors_i\big).
    \label{eq:identity}
\end{equation}
Intuitively, such an average structurally pushes the identity $\idpose_i$ toward invariance to rigid motion.
Finally, we couple the identity $\idpose_i$ and the deformation nodes $\anchors_j$ with $\cpl$, whose output is supervised by a reconstruction loss:
\begin{equation}
    \losscross = \big\| \cpl\big(\idpose_i, \anchors_j\big) - \latent_j \big\|_2^2.
    \label{eq:cross}
\end{equation}
This training process is self-supervised and we refer to this loss as a \emph{cross-pose consistency loss}.
At inference, we compute the identity $\idlatent$ of the reference $\shaperef$ once in the same way (\cref{eq:identity}), and keep it fixed for the whole animation.

\mypara{Synchronized encoding}
Our cross-pose consistency loss compare the latents of the same asset in different poses token by token.
Encoded independently, each pose would have its own surface points and support points, so that the $\ell$-th tokens of two latents would describe unrelated parts of the asset.
We therefore need to encode all the poses of an asset in a \emph{synchronized} way.
Concretely, points $\ptsref$ are sampled once on the reference asset and every pose $i$ is obtained as $\pts_i = \warp_i(\ptsref)$, where $\warp_i$ applies the animation of the asset.
We also select the support points once, on one of the poses, and share their indices $\supp$ across all poses, such that for every pose i:
$
    \latent_i = \enc\big(\warp_i(\ptsref),\, \supp\big).
    \label{eq:sync}
$
Token $\ell$ is thus built around the same surface point in every pose, and two synchronized latents only differ by the pose of the asset.
During training, the nodes are selected among the same points $\ptsref$ and moved by the same $\warp_i$, which ensures synchronization.

\mypara{Representation-agnostic}
Since the VAE is frozen and all objectives are defined in latent space, the \decouplername/ \couplername pair is not tied to a specific VecSet latent.
To demonstrate this advantage, we train one pair for \triposg~\citep{li2025triposg} (outputting meshes) and one for \triposplat~\citep{2026triposplat} (outputting 3D Gaussians), with the same architecture and objectives.
We respectively write them $\dcp[\repmesh], \cpl[\repmesh]$ and $\dcp[\repgs], \cpl[\repgs]$ and drop the subscript when the formulation is generic.
Both pairs share the same deformation nodes, and their identities only differ in their number of tokens $\nlatents$, so a single motion generator can handle both.

\subsection{Generating Pose Sequences}
\label{sec:denoiser}

With the identity fixed, generating an animation reduces to generating a sequence of poses in the form of deformation nodes $\traj \in \mathbb{R}^{\nframes\times\nanchors\times\anchordim}$.
Specifically, the generator $\denoiser$ receives the identity code as a fixed condition and predicts the associated sequence of nodes:
\begin{equation}
    \trajpred = \denoiser\big(\trajnoisy, \fstep \,\big|\, \anchors_1, \anchorref, \idlatent, \vidfeat_{1:\nframes}\big).
    \label{eq:ours}
\end{equation}
Each node at each frame is one token, and self-attention is inflated over all $\nframes\nanchors$ tokens of the sequence, as in \actionmesh~\citep{actionmesh2026}.
Each token is also concatenated with the reference node of the same index, which identifies the surface point it follows.
The first frame $\anchors_1$ is known and enters noise-free at flow step $0$; for a single window, it is the reference itself, $\anchors_1 = \anchorref$.
The video and the identity condition the generator through cross-attention.
Unlike~\citep{actionmesh2026,yenphraphai2025shapegen4d}, the identity is never denoised and thus cannot drift.

\mypara{Mesh/Gaussians compatibility}
Since the nodes are defined in the same way for both representations, only the identity depends on the representation.
Therefore, we train a single generator $\denoiser$ jointly on meshes and 3D Gaussians.
The identity tokens of each representation are mapped into a shared identity space by a learned linear map, one per representation, before entering the cross-attention.

\mypara{Training}
We train $\denoiser$ with rectified flow~\citep{liu23flow,lipman22flow} on the deformation node sequences, with the \decouplername of each representation frozen: given the noisy input $\trajnoisy = (1-\fstep)\,\traj + \fstep\,\boldsymbol{\epsilon}$, built from a ground-truth sequence $\traj$ and Gaussian noise $\boldsymbol{\epsilon}$, it regresses the velocity with an $\mathcal{L}_2$ objective.
Architecture and training details are given in the supplementary material.

\begin{figure*}[t]
  \centering
  \includegraphics[width=\textwidth]{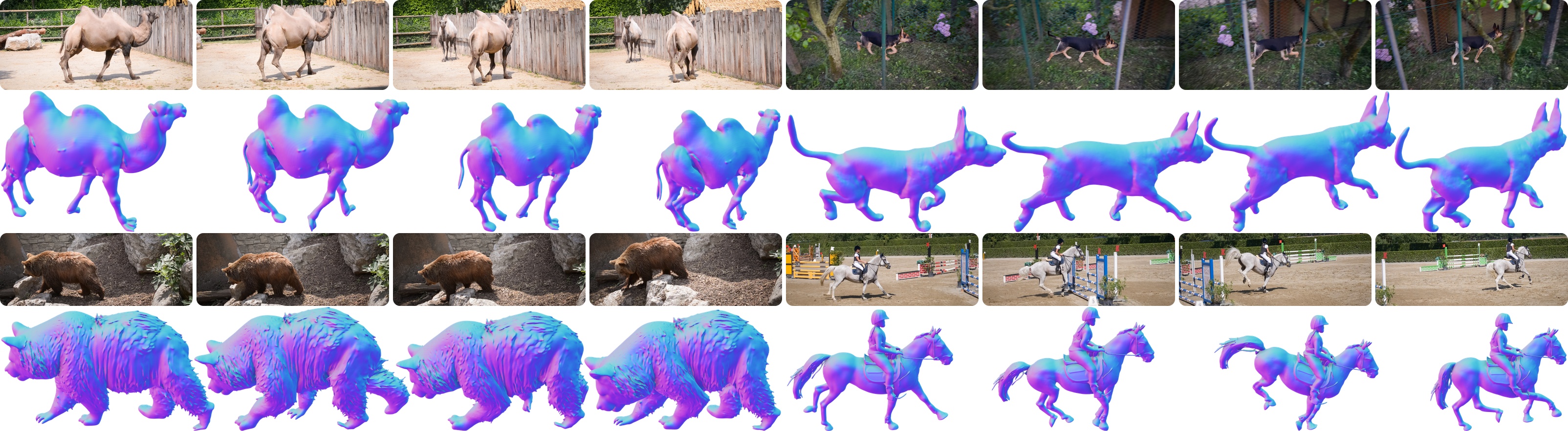}
  \caption{\textbf{Qualitative results on real-world videos from DAVIS~\citep{Perazzi2016DAVIS}.}
  Although it is only trained on synthetic data, our method reconstructs complex real-world motions, even when the object is partly occluded, as the dog behind the branches (top right). 
  See supplemental. 
  }
  \label{fig:davis}
\end{figure*}

\mypara{Long generation inference}
\label{sec:longhorizon}
To generate sequences longer than $\nframes$ frames, we split the video into overlapping windows of $\nframes$ frames, each starting from the last frame of the previous window, and generate them one after the other.
All windows share the reference nodes and the identity, computed once; only the known first frame changes: $\anchors^{w}_{1} = \anchorref$ for $w{=}1$ and $\anchors^{w}_{1} = \widehat{\anchors}^{w-1}_{\nframes}$ otherwise, where $\widehat{\anchors}^{w}_{1:\nframes}$ are the nodes predicted for window $w$.
During training, the first frame of a clip is not always the reference, so that the generator also handles known first frames in another pose.
Since the identity is never regenerated, errors cannot build up on it across windows; only the node sequence is extended over time.

\subsection{Pose Sequence to Animated Asset}
\label{sec:graph}

The predicted sequence can be turned into an animated asset in two ways: coupling each pose with the fixed identity and decoding it with the VAE, or deforming the reference asset directly with the predicted nodes.
For meshes, we deform the reference mesh, since decoding every frame would produce a different topology at each frame, which breaks textures and most downstream uses.
The output is thus a direct animation of the reference mesh.
For 3D Gaussians, we decode every frame, as described at the end of this section.

\mypara{Geodesic skinning}
Let $\meshref = (\verts, \faces)$ be the reference mesh.
At inference, we select the nodes $\anchorref$ among its vertices.
Each vertex $v$ is influenced by its $\nskin$ geodesically nearest nodes $\nbr_{\nskin}(v)$, with Gaussian weights of the geodesic distance $\geod(v,k)$ on the mesh,
\begin{equation}
    \skinw_{vk} \propto \exp\!\left( - \frac{\geod(v,k)^2}{2\,\bandwidth_v^2} \right), \quad k \in \nbr_{\nskin}(v),
\end{equation}
normalized to sum to one, and $\skinw_{vk}=0$ otherwise, where the bandwidth $\bandwidth_v$ adapts to the local node density.
Geodesic distances prevent parts that are close in space but far apart on the surface from moving together.

\mypara{Mesh deformation}
Each predicted node gives a rigid transform from the reference to frame $t$.
Its rotation $\rot_k^t$ is the predicted one, since rotations are relative to the reference, and its translation $\trans_k^t = \apos_k^t - \rot_k^t \apos_k^{*}$ maps the reference node onto the predicted one.
Each vertex is then moved by Linear Blend Skinning:
\begin{equation}
    \vtx_v^t = \sum_{k=1}^{\nanchors} \skinw_{vk} \big( \rot_k^t \, \vtx_v^{*} + \trans_k^t \big).
\end{equation}
In practice, we skin the mesh with $1024$ nodes instead of $\nanchors$: the extra ones are selected on the reference by FPS and follow the predicted nodes by as-rigid-as-possible interpolation~\citep{sorkine2007arap}, with the positions of the predicted nodes kept fixed.
The faces $\faces$ are unchanged, so the animated mesh has a constant topology, and attributes such as textures and UV maps simply carry over.

\mypara{3D Gaussians}
We couple each predicted pose with the fixed identity,
\begin{equation}
    \latentpred_t = \cpl[\repgs]\big(\idlatent, \widehat{\anchors}_t\big),
\end{equation}
and decode these latents with the \triposplat~\citep{2026triposplat} decoder, which yields one independent set of 3D Gaussians per frame $t$.
This per-frame decoding is the most expressive, since the Gaussians of each frame are placed freely to match the new pose.
Correspondences across frames also matter less than for meshes, since Gaussians carry no connectivity or texture map.
All frames are still decoded from the same identity, which therefore cannot drift.

\section{Experiments}
\label{sec:experiments}

We evaluate \name on video-to-4D generation, following the protocol of \actionmesh~\citep{actionmesh2026}.
Our experiments answer three questions.
First, by generating only the deformation nodes of a fixed identity, can we match or exceed methods that generate a full 3D latent at every frame, while being faster (\cref{sec:exp_actionbench})?
Second, does keeping the identity fixed prevent the asset from drifting over long sequences (\cref{sec:exp_long})?
Third, is the identity extracted by the \decouplername invariant to the pose and to rigid motions, while still distinguishing different assets (\cref{sec:exp_analysis})?
We then ablate our main components (\cref{sec:exp_analysis}).
We report both instantiations, \namemesh built on \triposg and \namegs built on \triposplat, which share the same motion diffusion model.

\subsection{Experimental setup}
\label{sec:exp_setup}

\mypara{Benchmark and metrics}
We evaluate on \actionbench~\citep{actionmesh2026}, 128 synthetic animated objects from Objaverse-XL~\citep{deitke_objaverse-xl_2023}, each with a 16-frame video from a single camera and a tracked ground-truth point cloud; none is seen during training.
We consider two tasks: in \vidtofour, the only input is the video; in \vidthreedtofour, every method also receives the same first-frame mesh, so that only the animation is compared.
For meshes, we report the three Chamfer-based metrics of \actionmesh: \cdthree evaluates each frame after aligning it to the ground truth with ICP~\citep{BeslICP}, \cdfour the whole sequence after a single alignment on the first frame, and \cdm the motion, through correspondences fixed on the first frame, for methods whose output keeps them over time.
For 3D Gaussians, we report \lpips, \psnr and \ssim on renders in novel views, after aligning each sequence as for \cdfour.
Details are given in the supplementary material.

\begin{figure*}[t]
  \centering
  \includegraphics[width=\textwidth]{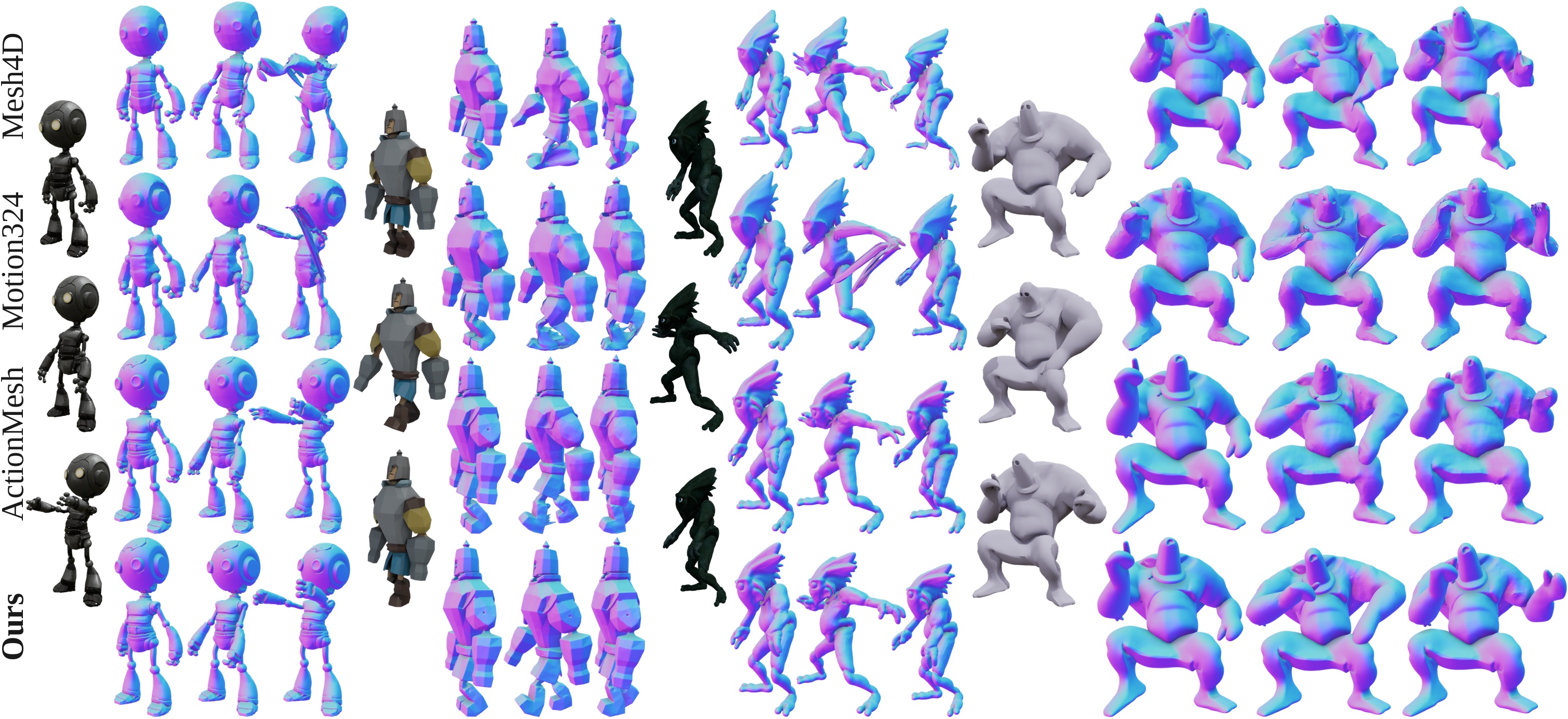}
  \caption{\textbf{Qualitative comparison (meshes).}
  Mesh4D~\citep{jiang26mesh4d} and Motion324~\citep{chen2026motion3to4} distort the mesh on fast motions, and \actionmesh~\citep{actionmesh2026} alters thin parts of the asset over the animation (left hand of the fourth example).
  In contrast, by keeping the identity fixed, our method faithfully reconstructs the motion of the video while preserving the geometry of the asset.
  See the project webpage for video results.}
  \label{fig:qual_mesh}
\end{figure*}

\begin{table}[t]
  \centering
  \small
  \caption{\textbf{\Vidtofour on \actionbench (meshes).}
  Video-to-4D methods animate a 3D source mesh built by different image-to-3D model~\citep{li2025triposg,hunyuan3d20,hunyuan3d21}. 
  We run our method with each of these 3D sources and color-code rows sharing the same 3D source.}
  \label{tab:benchmark_mesh}
  \setlength{\tabcolsep}{2pt}
  \begin{tabularx}{\columnwidth}{@{}lXcccc@{}}
    \toprule
    Method & 3D source & $\cdfourm\!\downarrow$ & $\cdthreem\!\downarrow$ & $\cdmm\!\downarrow$ & Time (s) \\
    \midrule
    TRELLIS.2 & \nosrc & 0.145 & 0.062 & --    & 67 \\
    TripoSG                             & \nosrc & 0.140 & 0.057 & --    & 92 \\
    TRELLIS                       & \nosrc & 0.138 & 0.064 & --    & 43 \\
    \rowcolor{srcHyA}   Motion324 & H3D-2.0 & 0.083 & 0.063 & 0.180 & 82 \\
    \rowcolor{srcHyB}   Mesh4D         & H3D-2.1 & 0.080 & 0.058 & 0.175 & 36 \\
    \rowcolor{srcTripo} ActionMesh    & TripoSG & 0.066 & 0.057 & 0.128 & 91 \\
    \midrule
    \rowcolor{srcTripo} Ours           & TripoSG & 0.063 & 0.056 & 0.113 & 8 \\
    \rowcolor{srcHyA}   Ours           & H3D-2.0 & \underline{0.058} & \underline{0.050} & \underline{0.107} & 38 \\
    \rowcolor{srcHyB}   Ours           & H3D-2.1 & \textbf{0.055} & \textbf{0.046} & \textbf{0.106} & 21 \\
    \bottomrule
  \end{tabularx}
\end{table}

\mypara{Baselines}
We select recent baselines with publicly available code.
For meshes, we compare with the image-to-3D models TRELLIS.2~\citep{xiang2025nativecompactstructuredlatents}, \triposg~\citep{li2025triposg} and TRELLIS~\citep{xiang2024structured}, and the video-to-4D methods Motion324~\citep{chen2026motion3to4}, Mesh4D~\citep{jiang26mesh4d} and \actionmesh~\citep{actionmesh2026}.
Each video-to-4D method animates a mesh built from the first frame by an image-to-3D model (respectively Hunyuan3D 2.0~\citep{hunyuan3d20}, Hunyuan3D 2.1~\citep{hunyuan3d21} and \triposg); we also animate each of these meshes with our method (\vidthreedtofour).
For 3D Gaussians, the image-to-3D models are \triposplat~\citep{2026triposplat} and TRELLIS~\citep{xiang2024structured}, and the video-to-4D methods STAG4D~\citep{zeng2024stag4d}, GVFD~\citep{zhang2025gaussian}, DreamGaussian4D~\citep{dg4d2024}, L4GM~\citep{ren2024l4gm} and SS4D~\citep{li2025ss4d}.

\subsection{Comparison with prior work}
\label{sec:exp_actionbench}

\mypara{Meshes}
Given the same 3D input, \namemesh outperforms every video-to-4D baseline on all three metrics (\cref{tab:benchmark_mesh}): it improves \cdthree, \cdfour and \cdm by respectively 2\%, 4\% and 11\% over \actionmesh, and by at least 20\%, 30\% and 39\% over Motion324 and Mesh4D.
Our scores also improve with stronger image-to-3D models; we use \triposg by default, since it gives strong results while being the fastest.
Qualitatively (\cref{fig:qual_mesh}), the baselines distort the mesh on fast motions or progressively alter its thin parts, such as the left hand of the fourth example, whereas our method preserves the geometry of the asset, since its identity, by construction, is kept fixed.

\begin{figure}[t]
  \centering
  \includegraphics[width=\linewidth]{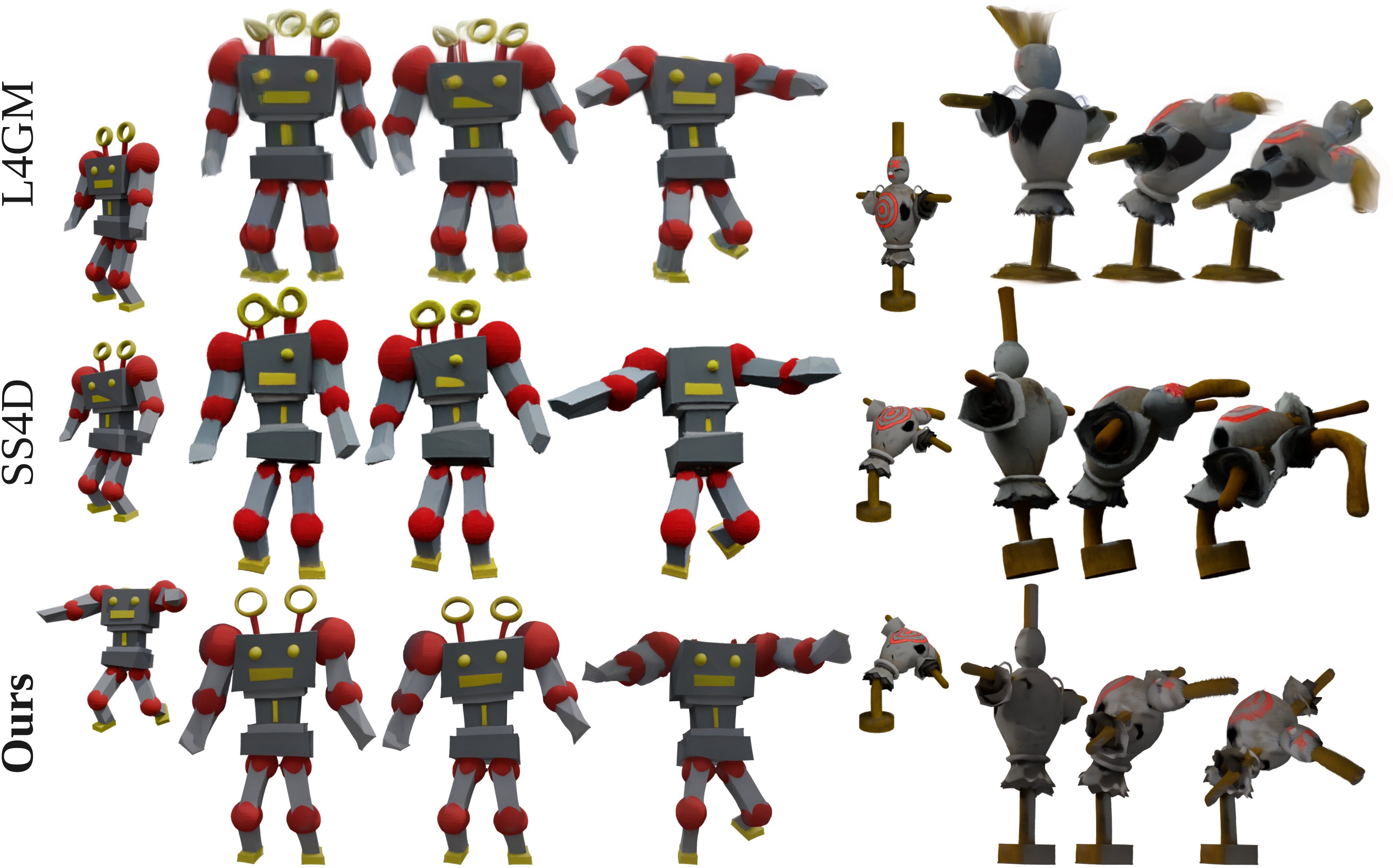}
  \caption{\textbf{Qualitative comparison (3D Gaussians).}
  L4GM~\citep{ren2024l4gm} and SS4D~\citep{li2025ss4d} blur fast-moving parts.
  In contrast, our method keeps the asset sharp over the whole motion.
  }
  \label{fig:qual_gs}
\end{figure}

\mypara{3D Gaussians}
\namegs obtains the best scores on all three metrics (\cref{tab:benchmark_splat}): compared with the best prior work for each metric, it reduces \lpips by 15\% and improves \psnr by 0.88\,dB and \ssim by 0.056.
Qualitatively (\cref{fig:qual_gs}), L4GM and SS4D blur fast-moving parts, whereas our method keeps the asset sharp.
See the project webpage for more video results.

\begin{table}[t]
  \centering
  \small
  \caption{\textbf{\Vidtofour on \actionbench (3D Gaussians).}
  We compare with state-of-the-art image-to-3D models and video-to-4D methods.
  Our method outperforms competitors across all metrics.}
  \label{tab:benchmark_splat}
  \setlength{\tabcolsep}{3pt}
  \begin{tabular*}{\columnwidth}{@{\extracolsep{\fill}}lcccc@{}}
    \toprule
    Method & $\lpipsm\!\downarrow$ & $\psnrm\!\uparrow$ & $\ssimm\!\uparrow$ & Time (s) $\downarrow$ \\
    \midrule
    TripoSplat~\citep{2026triposplat}            & 0.186 & 15.22 & 0.797 & 141  \\
    TRELLIS~\citep{xiang2024structured}          & 0.184 & 15.20 & 0.800 & 53   \\
    STAG4D~\citep{zeng2024stag4d}               & 0.200 & 15.88 & 0.801 & 2476 \\
    GVFD~\citep{zhang2025gaussian}               & 0.198 & 15.27 & 0.799 & 11   \\
    DreamGaussian4D~\citep{dg4d2024}            & 0.180 & 15.95 & 0.806 & 297  \\
    L4GM~\citep{ren2024l4gm}                     & 0.178 & \underline{16.31} & \underline{0.809} & 3    \\
    SS4D~\citep{li2025ss4d}                      & \underline{0.164} & 15.87 & 0.808 & 45   \\
    Ours (3DGS)                                  & \textbf{0.139} & \textbf{17.19} & \textbf{0.865} & 22   \\
    \bottomrule
  \end{tabular*}
\end{table}

\begin{table}[t]
  \centering
  \small
  \caption{\textbf{\vidthreedtofour on \actionbenchlong (meshes).}
  All methods animate the ground-truth first-frame mesh over 91 frames.
  Our method outperforms all baselines across all metrics.}
  \label{tab:benchmark_long}
  \setlength{\tabcolsep}{4pt}
  \begin{tabular*}{\columnwidth}{@{\extracolsep{\fill}}lccc@{}}
    \toprule
    Method & $\cdfourm\!\downarrow$ & $\cdthreem\!\downarrow$ & $\cdmm\!\downarrow$ \\
    \midrule
    Motion324~\citep{chen2026motion3to4} & 0.094 & 0.054 & 0.260 \\
    Mesh4D~\citep{jiang26mesh4d}         & 0.071 & 0.044 & 0.190 \\
    ActionMesh~\citep{actionmesh2026}    & \underline{0.059} & \underline{0.039} & \underline{0.158} \\
    Ours (mesh)                          & \textbf{0.049} & \textbf{0.030} & \textbf{0.122} \\
    \bottomrule
  \end{tabular*}
\end{table}

\mypara{Efficiency}
Our denoiser is token-efficient: over a window of 16 frames, it attends to $16\cdot128{=}2048$ node tokens, the size of a single \triposg latent, instead of $16\cdot2048{=}32768$ latent tokens for \actionmesh (\cref{sec:denoiser}).
End to end, on one NVIDIA H100 GPU, \namemesh takes 8\,s per object against 91\,s for \actionmesh ($11\times$ faster), and is the fastest mesh method (\cref{tab:benchmark_mesh}).
Without the image-to-3D step, which both share, animating a given mesh takes 3.2\,s against 86\,s ($27\times$ faster).
\namegs takes 22\,s and is only slower than the feed-forward L4GM and GVFD, which obtain lower scores on all three metrics (\cref{tab:benchmark_splat}).

\subsection{Long sequences}
\label{sec:exp_long}

As 16 frames are too short to expose errors that build up over time, we introduce and release \actionbenchlong.
It keeps the 48 \actionbench objects whose animation lasts at least 91 frames and is not near-static, and evaluates their first 91 frames.
We compare \namemesh with the video-to-4D baselines, all animating the ground-truth first-frame mesh (\cref{tab:benchmark_long}).
\namemesh outperforms them on all metrics; its gain over \actionmesh widens to 23\%, 17\% and 23\% on \cdthree, \cdfour and \cdm, from 2\%, 4\% and 11\% on \actionbench.
We attribute this to our fixed identity, which cannot drift, whereas \actionmesh regenerates it with the pose at every frame (\cref{sec:longhorizon,fig:splash}).

\subsection{Further experiments}
\label{sec:exp_analysis}

\mypara{Pose-invariant identity}
For each object of \actionbench, we encode its first frame and a transformed version of it, with a new pose (its last frame), a random rigid motion, or both, in a synchronized way.
We then retrieve the transformed version among the first frames of all objects, from either the VAE latent $\latent$ or the identity $\idlatent$ (\cref{tab:coupling_retrieval}).
The VAE latent retrieves most objects, but under a rigid motion it is almost as far from the same object as from other objects.
In contrast, the identity retrieves every object in all settings and is much closer to the same object than to other objects.

\begin{table}[t]
  \centering
  \small
  \caption{\textbf{Identity retrieval.}
  Top-1 retrieval of each \actionbench object among all objects after a pose change, a rigid motion, or both, from the synchronized VAE latent $\latent$ or the identity $\idlatent$.
  Ratio: distance to the same object over distance to other objects.}
  \label{tab:coupling_retrieval}
  \setlength{\tabcolsep}{2pt}
  \begin{tabular*}{\columnwidth}{@{\extracolsep{\fill}}llcccccc@{}}
    \toprule
    & & \multicolumn{2}{c}{Pose} & \multicolumn{2}{c}{Rigid} & \multicolumn{2}{c}{Pose + rigid} \\
    \cmidrule(lr){3-4} \cmidrule(lr){5-6} \cmidrule(l){7-8}
    & & Top-1 $\uparrow$ & Ratio $\downarrow$ & Top-1 $\uparrow$ & Ratio $\downarrow$ & Top-1 $\uparrow$ & Ratio $\downarrow$ \\
    \midrule
    \multirow{2}{*}{Mesh} & $\latent$          & 99.2\% & 0.47 & 90.6\% & 0.85 & 82.7\% & 0.89 \\
                          & $\idlatent$        & \textbf{100\%} & \textbf{0.09} & \textbf{100\%} & \textbf{0.03} & \textbf{100\%} & \textbf{0.10} \\
    \midrule
    \multirow{2}{*}{3DGS} & $\latent$          & \textbf{100\%} & 0.39 & 98.4\% & 0.78 & 98.4\% & 0.81 \\
                          & $\idlatent$        & \textbf{100\%} & \textbf{0.09} & \textbf{100\%} & \textbf{0.08} & \textbf{100\%} & \textbf{0.14} \\
    \bottomrule
  \end{tabular*}
\end{table}

\begin{table}[t]
\centering
\caption{\textbf{Ablation study.}
We evaluate key components of our model on \actionbench meshes decoded from each predicted pose.}
\label{tab:ablation}
\begin{tabular}{@{}lccc@{}}
\toprule
Ablation type & $\cdfourm\!\downarrow$ & $\cdthreem\!\downarrow$ & Time (s) \\
\midrule
Full model                                   & \underline{0.063} & \textbf{0.055}    & 8 \\
\quad w/o identity $\idlatent$               & 0.066             & 0.057             & 8 \\
\quad w/ node directions                     & 0.065             & \underline{0.056} & 8 \\
\quad w/ $\nanchors{=}64$ nodes              & 0.066             & 0.057             & 7 \\
\quad w/ $\nanchors{=}256$ nodes             & \textbf{0.062}    & \textbf{0.055}    & 13 \\
\bottomrule
\end{tabular}
\end{table}

\mypara{Ablation study}
\cref{tab:ablation} ablates our main components on \actionbench.
To isolate the generation of the nodes, we decode each predicted pose with the \couplername and the VAE instead of deforming the mesh (\cref{sec:graph}).
Removing the identity from the denoiser degrades both metrics, showing that it helps predict a motion consistent with the asset.
Replacing the rotation of each node by a single direction also degrades them, since a direction leaves the rotation around itself undetermined.
Finally, 64 nodes degrade both metrics, while 256 barely improve, but make the denoiser much slower.

\mypara{Real-world videos}
\cref{fig:davis} shows results on real-world videos from DAVIS~\citep{Perazzi2016DAVIS}, where a segmentation model isolates the foreground object.
Although only trained on synthetic data, our method follows complex motions over the full length of the videos, such as a horse galloping with its rider or a dog running behind occluding branches.

\section{Conclusion}
\label{sec:conclusion}

We presented \name, which animates a given mesh or set of 3D Gaussians to follow the motion of a video.
Our key insight is to factor a 3D latent into a fixed identity and a compact, interpretable pose given by deformation nodes.
Animation thus reduces to generating pose sequences, with one motion diffusion model for both representations.
On \actionbench, \name outperforms prior work for both representations while being an order of magnitude faster than \actionmesh, and widens its lead on long sequences.

\mypara{Limitations and future work}
Since \name animates one reference shape, it cannot model topology changes or emerging parts.
As such changes are sparse in time compared with the per-frame motion, a promising direction is to generate occasional identity updates jointly with the motion.
Beyond video-to-4D, the same factorization could support text-to-animation, by conditioning the denoiser on text instead of video.
Finally, the nodes could serve as an interface for agentic motion editing: they are simpler to manipulate than vertices, are defined for any shape, and, coupled with the identity, each carry a semantic meaning.

\clearpage
{
    \small
    \bibliographystyle{ieeenat_fullname}
    \bibliography{refs/main}
}
\clearpage
\appendix
\setcounter{page}{1}

\twocolumn[{
\centering
\Large
\textbf{\thetitle}
\vspace{0.5em}Supplementary Material
\vspace{1.0em}
\begin{center}
\end{center}
\vspace{-0.5cm}
\vspace{0.7cm}
}]

\noindent In this supplementary document, we first present additional results (\cref{secsup:results}): video results, a comparison on Motion80~\citep{chen2026motion3to4}, a runtime breakdown and additional ablations.
We then present an application of our shape factorization: separating the fused parts of the reference mesh (\cref{secsup:topology}).
Finally, we give implementation and evaluation details (\cref{secsup:details}).
All videos can be visualized on our project webpage \projectwebpage, including in-the-wild and DAVIS videos animated by our method, and video comparisons with prior work on \actionbench and \actionbenchlong.

\section{Additional results}
\label{secsup:results}

\mypara{Video results}
Our project webpage shows the results of the paper as videos, in three sections.
(i)~\emph{In-the-wild videos}: long real-world videos animated by our method, starting with the 270-frame video of \cref{fig:splash}, each shown as the animated mesh and as its deformation nodes, and compared with \actionmesh and two LLM agents.
(ii)~\emph{DAVIS videos}: DAVIS~\citep{Perazzi2016DAVIS} sequences (\cref{fig:davis}), animated as meshes and as 3D Gaussians by the same motion diffusion model.
(iii)~\emph{Comparisons with prior work}: meshes on \actionbenchlong in \vidthreedtofour, where every method animates the ground-truth first-frame mesh, and on \actionbench in \vidtofour, against Mesh4D~\citep{jiang26mesh4d}, Motion324~\citep{chen2026motion3to4} and \actionmesh (\cref{fig:qual_mesh}), and 3D Gaussians on \actionbench in \vidtofour, against STAG4D~\citep{zeng2024stag4d}, GVFD~\citep{zhang2025gaussian}, DreamGaussian4D~\citep{dg4d2024}, L4GM~\citep{ren2024l4gm} and SS4D~\citep{li2025ss4d} (\cref{fig:qual_gs}).
On \actionbenchlong, the mesh baselines keep their own pre-processing of the input mesh, which improves their results, so that their first frames differ slightly from the ground-truth mesh.

\mypara{LLM-agent baselines}
On the in-the-wild videos (i), we also compare with two LLM agents, GPT-6.1 Sol and Claude Opus 5.5, which animate the same reference mesh as our method.
Each agent receives this mesh and the RGBA frames of the video, starting from the frame the mesh was generated from, with the same instructions: animate the mesh in Blender to follow the video, keeping its first frame as close as possible to the reference pose, and export an animated GLB.
It may render and iterate until it judges the result good, in an isolated environment with only these inputs and Blender.
The agents take from 24 minutes to 2 hours 45 minutes per video, against less than a minute for our method (times on the webpage).

\mypara{Motion80}
Motion80~\citep{chen2026motion3to4} is the benchmark introduced with Motion324.
It contains 80 animated assets from Objaverse~\citep{deitke_objaverse_2022}, with various numbers of frames.
We keep the assets with at least 16 frames, and clip the sequences to their first 256 frames.
We evaluate \vidtofour on it in \cref{tab:supp_benchmark_motion80}.
As in \cref{tab:benchmark_mesh}, each \vidtofour method animates the mesh of its own image-to-3D model, and we run our method from each of them.
Given the same 3D input (\vidthreedtofour), our method improves \cdthree, \cdfour and \cdm by respectively 9\%, 13\% and 28\% over \actionmesh, and by at least 23\%, 27\% and 25\% over Motion324 and Mesh4D.

\begin{table}[t]
  \centering
  \small
  \caption{\textbf{\Vidtofour on Motion80~\citep{chen2026motion3to4} (meshes).}
  Video-to-4D methods animate a 3D source mesh built by different image-to-3D models~\citep{li2025triposg,hunyuan3d20,hunyuan3d21}.
  We run our method with each of these 3D sources and color-code rows sharing the same 3D source.
  Our method outperforms all baselines across all metrics.}
  \label{tab:supp_benchmark_motion80}
  \setlength{\tabcolsep}{4pt}
  \begin{tabularx}{\columnwidth}{@{}lXccc@{}}
    \toprule
    Method & 3D source & $\cdfourm\!\downarrow$ & $\cdthreem\!\downarrow$ & $\cdmm\!\downarrow$ \\
    \midrule
    \rowcolor{srcHyA}   Motion324      & H3D-2.0 & 0.087 & 0.062 & 0.222 \\
    \rowcolor{srcHyB}   Mesh4D         & H3D-2.1 & 0.085 & 0.059 & 0.194 \\
    \rowcolor{srcTripo} ActionMesh     & TripoSG & 0.076 & 0.057 & 0.207 \\
    \midrule
    \rowcolor{srcTripo} Ours           & TripoSG & 0.066 & 0.052 & \underline{0.150} \\
    \rowcolor{srcHyA}   Ours           & H3D-2.0 & \underline{0.063} & \underline{0.046} & 0.151 \\
    \rowcolor{srcHyB}   Ours           & H3D-2.1 & \textbf{0.061} & \textbf{0.045} & \textbf{0.145} \\
    \bottomrule
  \end{tabularx}
\end{table}

\begin{table}[t]
  \centering
  \small
  \caption{\textbf{Runtime breakdown on \actionbench (meshes).}
  Time per object of each stage, for 16 frames.
  Motion application deforms the reference mesh (ours), or decodes the latents and runs the second stage of \actionmesh.
  $\times N$ (shaded rows): speed-up of our method over \actionmesh.}
  \label{tab:supp_timing}
  \setlength{\tabcolsep}{4pt}
  \begin{tabularx}{\columnwidth}{@{}Xcc@{}}
    \toprule
    Stage (s) & Ours & ActionMesh \\
    \midrule
    Image-to-3D          & 4.7             &  4.7 \\
    Identity extraction  & 0.2             &   -- \\
    \rowcolor{oursrow}
    Motion denoising     & \speedup{2.5}{22} & 54.6 \\
    Motion application   & 0.5             & 31.5 \\
    \rowcolor{oursrow}
    \textbf{Total}       & \speedup{7.9}{11} & 90.8 \\
    \bottomrule
  \end{tabularx}
\end{table}

\mypara{Runtime breakdown}
\Cref{tab:supp_timing} splits the end-to-end time of our method for meshes in \cref{tab:benchmark_mesh} into stages, and compares it with \actionmesh.
Times are measured per object on one NVIDIA H100 GPU, after loading the models and running one warm-up sequence, and are averaged over 128 sequences of 16 frames.
Our method is $11\times$ faster than \actionmesh in \vidtofour generation (7.9\,s against 90.8\,s), and $27\times$ faster in \vidthreedtofour generation, where the 3D asset is given and the image-to-3D step is skipped (3.2\,s against 86.1\,s).
The image-to-3D step takes most of our time, and denoising the motion of 16 frames takes 2.5\,s, against 54.6\,s for \actionmesh ($22\times$ faster).

\mypara{Additional ablations}
Unlike the ablation of the main paper (\cref{tab:ablation}), which retrains our model and decodes each predicted pose, \cref{tab:supp_ablation} keeps the same trained model and only changes how it is used at inference, evaluated with the full pipeline as in \cref{tab:benchmark_mesh}.
Without classifier-free guidance on the video, all metrics degrade, \cdm the most (from 0.113 to 0.117), and a stronger guidance does not help either (0.115 at 2.0, 0.120 at 3.0).
The denoising is very stable: 5 or 10 steps already match our default 15 steps, and 30 steps do not improve them; we keep 15 steps, since fewer steps tend to add small jitters to the motion.
Finally, we change how the predicted nodes move the vertices of the mesh: skinning it directly with the 128 predicted nodes instead of the 1024 densified ones, or with $\nskin{\in}\{2,4,8\}$ nodes per vertex, stays within 0.001 of the default on every metric.
Our predicted motion is thus robust to how it is applied to the vertices of the mesh.

\section{Fixing the reference topology}
\label{secsup:topology}

\begin{figure*}[t]
  \centering
  \includegraphics[width=\textwidth]{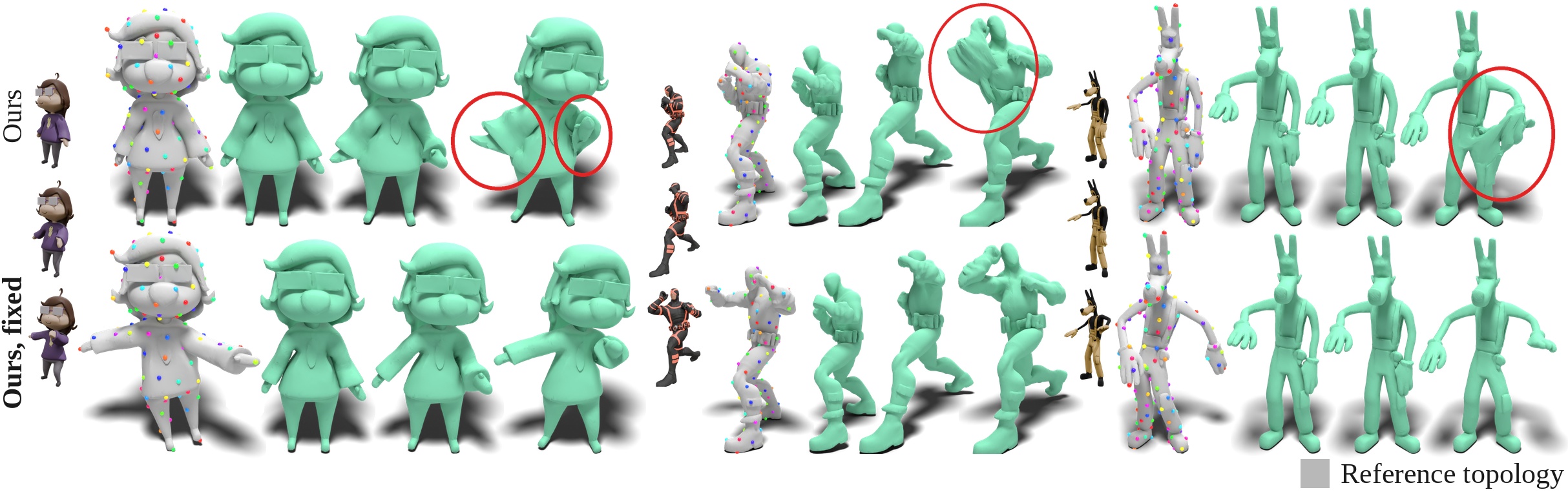}
  \caption{\textbf{Fixing the reference topology.}
  (\textit{Top}) Parts that touch in the first frame, such as arms against the body, are often fused in the reference mesh (gray, with its deformation nodes), so that the faces between them stretch into membranes when the animation moves them apart (circled in red).
  (\textit{Bottom}) Enabled by our explicit pose representation, a simple optimization separates the conflicting nodes, close in the reference but apart during the animation (same colors: same nodes).
  We decode the reference mesh in this new pose with the same identity, and deform it instead: the fused parts now separate, with a constant topology.}
  \label{fig:supp_separated_reference}
\end{figure*}

In the \vidtofour setting, the reference mesh is generated from the first video frame by an image-to-3D model.
Parts that touch in this frame, such as arms resting against the body, are often merged into a single surface (\cref{fig:supp_separated_reference}, top).
Since our method deforms the reference mesh (\cref{sec:graph}), when the animation moves these \emph{fused parts} apart, the faces between them stretch into large membranes (circled in red), which severely degrades the animated mesh.
We fix this with a simple application of our shape factorization: keeping the identity of the reference \textbf{fixed}, we decode the reference mesh again in a new \textbf{pose} where the fused parts are apart, so that its topology separates them.

\begin{table}[t]
\centering
\small
\caption{\textbf{Additional ablations on \actionbench (meshes).}
We vary the sampling and the mesh deformation of the same trained model.
Default: 15 steps, guidance scale 1.4, and $\nskin{=}6$ geodesic neighbors among 1024 nodes densified from the 128 predicted ones.}
\label{tab:supp_ablation}
\setlength{\tabcolsep}{12pt}
\begin{tabular}{@{}lccc@{}}
\toprule
Inference & $\cdfourm\!\downarrow$ & $\cdthreem\!\downarrow$ & $\cdmm\!\downarrow$ \\
\midrule
Default                                   & \textbf{0.063}    & \textbf{0.055}    & \textbf{0.113} \\
\multicolumn{4}{@{}l}{\textit{Sampling}} \\
\quad w/o guidance                        & 0.065             & \underline{0.056} & 0.117          \\
\quad w/ guidance 2.0                     & \textbf{0.063}    & \underline{0.056} & 0.115          \\
\quad w/ guidance 3.0                     & 0.065             & 0.057             & 0.120          \\
\quad w/ 5 steps                          & \textbf{0.063}    & \textbf{0.055}    & \textbf{0.113} \\
\quad w/ 10 steps                         & \textbf{0.063}    & \textbf{0.055}    & \textbf{0.113} \\
\quad w/ 30 steps                         & \underline{0.064} & \underline{0.056} & \underline{0.114} \\
\multicolumn{4}{@{}l}{\textit{Mesh deformation}} \\
\quad w/o densification                   & \textbf{0.063}    & \textbf{0.055}    & \underline{0.114} \\
\quad w/ $\nskin{=}2$                     & \textbf{0.063}    & \textbf{0.055}    & \textbf{0.113} \\
\quad w/ $\nskin{=}4$                     & \textbf{0.063}    & \textbf{0.055}    & \textbf{0.113} \\
\quad w/ $\nskin{=}8$                     & \textbf{0.063}    & \textbf{0.055}    & \textbf{0.113} \\
\bottomrule
\end{tabular}
\end{table}

\mypara{Problem statement}
We start from the reference mesh $\meshref$ with fused parts, from its factorization into the identity $\idlatent$ and the reference nodes $\anchorref$ (\cref{sec:decoupling}), and from the node sequence $\trajpred$ predicted from the video (\cref{sec:denoiser}).
Fused parts are only an issue if the animation moves them apart, so the predicted node sequence tells which ones must be separated.
We seek a refined reference mesh $\meshsep$ with the same identity, in which these fused parts are separated.

\mypara{Separated reference nodes}
In $\trajpred$, we first find the fused parts as \emph{conflicting} pairs of nodes: pairs that are close together in $\anchorref$ but move apart during the animation.
We then build a simple optimization over the positions and rotations of the nodes around these conflicting pairs, with two losses.
A repulsive loss pushes the two nodes of each conflicting pair apart, while an attractive loss keeps every node close to its neighbors as in the reference, so that rigid parts move as a whole.
This gives the separated reference nodes $\anchorsep$, a pose of the asset in which the conflicting nodes are apart.

\mypara{Refined reference mesh}
We couple the exact same identity $\idlatent$ with these nodes into the latent $\latentsep = \cpl[\repmesh](\idlatent, \anchorsep)$, and decode it with the VAE into the refined reference mesh $\meshsep$.
Since the identity is not modified, $\meshsep$ is the same asset as $\meshref$ in another pose, in which the fused parts are now well separated surfaces (gray mesh in the bottom row of \cref{fig:supp_separated_reference}).
We then animate $\meshsep$ with the same node sequence $\trajpred$: its topology stays constant over the animation, and the fused parts now move apart freely (\cref{fig:supp_separated_reference}, bottom).
This refinement only requires a short optimization over the $\nanchors$ nodes and a single decoding, without any retraining.

\section{Implementation details}
\label{secsup:details}

\mypara{Training data}
We train all modules on an internal corpus of 34.1K animated assets, each a mesh animated by a skeleton, from which we build all training samples offline.
Each asset is normalized with a single center and scale over its whole animation, and each frame is rendered with Blender at $512\times512$.
At the first frame, we sample once an oriented point cloud of 500,000 points on its watertight surface, each with its skinning weights, so that the stored skeleton animation moves it to any keyframe~\citep{magnenat1988lbs}, as $\warp_i$ in \cref{eq:sync}.
For 3D Gaussians, the points are instead sampled on the original surface, following the encoding procedure of \triposplat~\citep{2026triposplat} to obtain a point cloud with features.
The deformation nodes are $\nanchors$ points of this cloud selected by FPS, so that animating the oriented point cloud (positions and rotations) directly gives their sequence $\traj$ (\cref{eq:ours}).

\mypara{\Decouplername and \couplername}
The \decouplername and the \couplername share the same transformer architecture, with width 2048 and 16 attention heads.
Each takes two streams of tokens: the $\nlatents$ tokens of the latent $\latent$ (\decouplername) or of the identity $\idpose$ (\couplername), and the $\nanchors$ tokens of the nodes $\anchors$, each node being linearly projected to one token with an embedding of its index.
Each stream is first processed by 2 per-stream self-attention blocks, and both streams are then concatenated and processed by 6 joint self-attention blocks.
Finally, the node tokens are dropped, and the other $\nlatents$ tokens are projected to the dimension $\latentdim$ of the latent, for the identity (\decouplername) as for the latent (\couplername): $\nlatents{=}2048$ and $\latentdim{=}64$ for meshes~\citep{li2025triposg}, and $\nlatents{=}8192$ and $\latentdim{=}16$ for 3D Gaussians~\citep{2026triposplat}.
Both are trained jointly, end to end, with the cross-pose consistency loss of \cref{sec:decoupling}, on two frames $i$ and $j$ of one animated asset per training sample.
We train each pair with the Muon optimizer~\citep{jordan2024muon} in bfloat16 mixed precision on 64 H100 GPUs for 1 day.

\mypara{Motion diffusion model}
The motion diffusion model $\denoiser$ is a diffusion transformer with 21 blocks of width 2048 and 16 attention heads.
Each block applies a self-attention inflated over the $\nframes\nanchors = 16\cdot128 = 2048$ node tokens of all frames, with rotary embeddings of the frame index, then a per-frame cross-attention, in which the tokens of frame $t$ attend to the video features $\vidfeat_t$ of that frame, extracted with DINOv2 ViT-L/14~\citep{oquab2023dinov2}, and a cross-attention to the identity $\idlatent$, shared by all frames.
The nodes are tokenized as in the \decouplername, the flow step $\fstep$ of each frame is added as an extra token, and a linear head maps the output tokens back to the $\anchordim$ node channels.
Each training sample is a clip of $\nframes{=}16$ frames of one animation, with its video and its node sequence $\traj$, and we train with the rectified flow objective of \cref{sec:denoiser}.
The reference is the first frame of the clip for 60\% of the samples, and another frame of the animation otherwise, so that the known first frame is often in another pose than the reference (\cref{sec:longhorizon}); the video condition is dropped for 10\% of the samples, for classifier-free guidance.
We train $\denoiser$ jointly on both representations, with half of the GPUs on meshes and half on 3D Gaussians, with the same optimizer, precision and GPUs as the \decouplername, for 5 days.

\mypara{Inference}
The reference asset $\shaperef$ is generated from the first video frame $\frames_1$ by \triposg or \triposplat, and $\denoiser$ samples the node sequence $\trajpred$ (\cref{eq:ours}) with 15 steps and a classifier-free guidance scale of 1.4 on the video features $\vidfeat_{1:\nframes}$.
The mesh deformation (\cref{sec:graph}) uses the $\nskin{=}6$ geodesically nearest nodes $\nbr_{\nskin}(v)$ of each vertex $v$ among the $1024$ densified nodes, with a bandwidth $\bandwidth_v = \frac{1}{3}\max_{k\in\nbr_{\nskin}(v)}\geod(v,k)$.
Long sequences are generated in windows of $\nframes{=}16$ frames that overlap by one frame (\cref{sec:longhorizon}).

\mypara{Mesh metrics}
We sample points on each predicted mesh and align them to the ground truth with a gradient-based ICP~\citep{BeslICP}: \cdthree aligns every frame separately, and \cdfour uses a single alignment for the whole sequence, fitted on the first frame.
The Chamfer distance of a frame is the sum, over both directions, of the mean (non-squared) Euclidean distance from each point to its nearest neighbor in the other point cloud, computed on the same number of points for both.
For \cdm, the points are sampled once on the predicted mesh and carried by it, with the same faces and barycentric coordinates in every frame, and each ground-truth point is matched to its nearest predicted point at the first frame, and conversely.
After the alignment of \cdfour, \cdm is the sum, over both directions, of the distance between matched points, averaged over all frames and points.

\mypara{3D Gaussian metrics}
Since \actionbench provides the ground-truth point cloud along with each video, we align each predicted sequence onto it before rendering, with a single similarity transformation selected as for \cdfour and fitted on points of the visible surface of the Gaussians rather than on their centers.
Photometric metrics are very sensitive to small misplacements, so this 3D alignment lets them score the quality of the 3D Gaussians rather than a pixel-perfect placement of the object in the input camera, whose conventions differ between methods.
The ground truth is rendered from 16 views on a ring around the object, with uniform azimuths, one of which is the input view, and each predicted frame is rendered in one of the 15 other views, drawn at random for each frame and the same for every method.
We compare it with the ground-truth render of that view, on a white background, with \lpips (VGG backbone), \psnr and \ssim.
For both representations, all metrics are averaged over the frames of a sequence, then over the objects.

\clearpage

\end{document}